# Governing an AI-Built Evaluation

*A Controlled Study of the audit-xls Agent Skill*

Gregory M. Ruddell

SnailSafe AI, Carson City, Nevada, USA

---

## ABSTRACT

As AI coding agents take on more implementation work, the engineer's main task shifts from writing code to specifying behaviour in advance and demonstrating that it was achieved. This report describes a 13-stage, protocol-driven methodology that applies established systems-engineering, verification-and-validation and experimental controls to AI-built systems under continuous human authority, with evidence and written human authorization required at each major transition.

The methodology is demonstrated in SKV-01, a controlled evaluation of Anthropic's published financial-spreadsheet auditing skill (`audit-xls`). An AI implementation agent built the evaluation system, including a separately implemented ground-truth oracle, mutation-tested deterministic scorers and a budget-controlled sandbox. Separate-context AI-assisted review, simulated runtime qualification and live testing each exposed defects that earlier layers had missed, including a client option that silently removed the skill from every request.

The experiment used 36 runs with Claude Sonnet 5.5 in 18 matched pairs over six synthetic workbooks, with the same auditing prompt in both configurations. Detection and localization were at ceiling in both configurations. Verified structured diagnosis was lower with the skill (15/18 against 18/18), from three classification failures; two of them, on the same planted defect, meet the pre-specified criterion for a reproducible failure. Mean API cost per run was 25.2% higher and mean run time 14.0% longer with the skill. Under the tested conditions, the skill-enabled configuration showed no measured benefit, at higher cost, and the author judged further skill optimization unjustified. The small corpus, ceiling effects and client-side delivery differences limit wider conclusions; independent reproduction and blinded adjudication of unmatched findings remain outstanding.

**Review status at this version.** The ground-truth oracle was reviewed before release. The review was AI-assisted (ChatGPT, in the separate review context), not an independent human verification: it recalculated the accounting relationships from the workbook inputs without running the oracle code, confirmed all six planted defects, and found no material deficiency affecting the ground truth for the tested corpus (Section 10; Appendix A, E37). A blinded human adjudication of the 27 findings that matched no planted defect has been approved but was outstanding when this version was prepared. The detection, localization and diagnosis counts (Section 8) were computed deterministically and do not depend on the adjudication. Every result that depends on it is stated as conditional on it (Sections 8 and 10). Its findings will be incorporated in a revised version.

**Terminology.** Two different AI agents appear in this report. The **implementation agent** ("the agent") is the host-side Claude Code session that built and operated the test system. The **experimental agent** is a separate Claude Code client process running the model under test (Claude Sonnet 5.5) inside the sandbox, with or without the skill. They shared no session and no context. The **Principal** is the human engineering authority, the author of this report. Every factual claim about SKV-01 is mapped to a project artifact in the evidence appendix (Appendix A), with its evidence status. Project labels (gates, revisions, outcome codes) are explained in the glossary (Appendix B).

---

# 1. Introduction

SKV-01 asked a narrow question: does Anthropic's published financial-spreadsheet auditing skill (`audit-xls`) show reproducible failures when an AI model audits financial workbooks? The commercial interest behind the question was whether such failures would reveal a skill worth optimizing. The project was engineered and executed on 4–5 December 2026 under the continuous direction of a human engineering authority, the Principal; the commercial research and skill selection that preceded it are outside its scope. An AI implementation agent built the entire test system. This report uses SKV-01 to document the methodology that governed that work, and reports its empirical result.

Section 2 reviews related work. Section 3 describes the methodology's thirteen stages, Section 4 the separation of responsibilities and the kinds of independence achieved, and Section 5 the layered verification. Section 6 gives the chronology, Section 7 six engineering examples, and Section 8 the empirical results. Sections 9 to 12 cover the failure-correction cycle, limitations, transferable value and conclusions. Section 13 discloses the roles of the AI systems involved, and Appendix A maps each factual claim to a project artifact.

The methodology's practices come from systems engineering, quality control and scientific verification. This report examines how they perform when an AI agent does much of the implementation and can be confidently wrong.

Five distinctions underlie the methodology.

**Table 1.** Five distinctions underlying the methodology.

| Distinction | What it means in practice |
| --- | --- |
| **Code generation vs. systems engineering** | An AI agent can produce a working proxy server in minutes. It can also *recommend* whether a proxy is the right control, what it must refuse and how to test it. Approving that design, and being accountable for it, remain the human engineering authority's responsibility. The decision must be written down before the code exists. |
| **AI review vs. empirical verification** | A reviewer, human or AI, can find defects and question assumptions by reading. Only executing the system against independent ground truth shows what it actually does. A review finding is a hypothesis until a test confirms it. |
| **Verification vs. validation** | *Verification:* does the implementation meet its specification (did the scorer apply the frozen rules)? *Validation:* does the specification serve its purpose (do these workbooks separate a good auditor from a poor one)? SKV-01 had verification failures, which were corrected and requalified. Its most important validation finding was that the corpus could not separate the two configurations on detection and localization; classification did differ. |
| **Model recommendation vs. human authorization** | The implementation agent proposed design changes, budget rules and execution orders. None took effect until the Principal issued a written ruling. Anything that spent money also needed an authorization file created by the Principal. |
| **AI consensus vs. scientific evidence** | Agreement among AI systems is not independent evidence. They may share training data, blind spots and the same misleading framing. Neither their statistical independence nor the correlation of their errors has been established. In SKV-01 the decisive evidence came from deterministic instruments, separately computed ground truth and preserved execution records. |

## 1.1 The hierarchy of evidence, and the ruling that acts on it

A claim moves towards acceptance as it gains forms of support it did not have before.

- **Items 1–5 are forms of evidence.** They are complementary, not a universal scientific ranking. Each answers a different question.
- **Item 6 is not evidence.** It is the engineering ruling: it determines what the evidence supports and authorizes the action that follows.

**Table 2.** The hierarchy of evidence, and the engineering ruling that acts on it.

| # | Form of evidence, or ruling | Question it answers | SKV-01 example |
|---|---|---|---|
| 1 | AI assertion | What does the implementer say it did? | The agent's completion report: "8/8 criteria PASS". |
| 2 | Independent review | Does someone outside the implementation agree, after trying to break it? | The AI-assisted review found three scorer defects the report had not mentioned. |
| 3 | Deterministic verification | Do executable tests show the specified behaviour? | 46 hand-computed scorer fixtures; regression tests for each revision. |
| 4 | Measurement qualification | Can the verifier itself detect failure? | Mutation testing of the scorer; negative controls for the oracle. |
| 5 | Empirical validation | What happens under the real operating conditions? | 36 live executions in a seeded order, in 18 matched pairs, with preserved records. |
| 6 | Engineering ruling *(a decision, not evidence)* | What does the evidence support, and what action is authorized next? | The Principal's GO, HOLD and acceptance rulings. |

**The principle:** an AI-generated claim is not an accepted engineering result until the appropriate evidence supports it. "Appropriate" depends on the claim:

- a claim about code behaviour needs (3), with the instrument qualified by (4);
- a claim about live behaviour needs (5);
- every acceptance needs (6).

**Contributions.** This report makes four contributions: (1) a controlled, paired evaluation of the `audit-xls` skill, reporting accuracy, cost and run time with and without it as delivered by the client; (2) a delivery failure in which a client option silently removed the skill while client-side indicators looked normal, and a check on the captured API request that detects it; (3) a preserved record of failure, diagnosis, bounded correction and requalification in an AI-built evaluation system; (4) the methodology itself, with an evidence taxonomy that separates AI assertion, review, verification, measurement qualification, empirical validation and human ruling.

## 2. Related work

SKV-01 draws on two bodies of work: recent research on LLM agent skills, and established practice in systems engineering, software testing and reproducible research. It draws its methods from both; its contribution is applying them to an AI-built evaluation system and reporting what they found.

### 2.1 Agent skill benchmarking

An *Agent Skill* is a folder of instructions, scripts and resources, centred on a `SKILL.md` file, that an agent can load when a task calls for it [1]. The format has since been published as an open specification [2]. Systematic evaluation of skills began in 2026. In its first version, SkillsBench comprised 86 tasks across 11 domains, each with curated skills and a deterministic verifier; 84 were evaluated and two were excluded. It reported that curated skills raised the average pass rate by 16.2 percentage points, with large variation across domains, while self-generated skills gave no benefit on average [3]. SWE-Skills-Bench evaluates 98 public software-engineering skills against real repositories and reports that 92 of them have no statistically significant effect [4]. SkillTester scores third-party skills for utility and security against matched no-skill baselines [5]. An ablation study that removes one section of a skill at a time reports that a skill can raise success substantially on one benchmark yet have no measurable effect on another [31]. OpenSkillEval audits 30 open-source skills over more than 600 generated task instances [6]. A systematization-of-knowledge paper surveys the skill lifecycle, design patterns and supply-chain risks [7].

### 2.2 Agent skill optimization

Reusable skill libraries for LLM agents predate the `SKILL.md` format; Voyager, for example, accumulated executable skills in an open-ended environment [8]. Recent work automates the creation and refinement of skills: EvoSkill evolves skill folders from failure feedback [9], SkillEvolver treats skill learning as a meta-skill [10], SkillOpt optimizes skills with an explicit search strategy [11], and Skill^∞ improves the optimizer's own meta-skill recursively [12]. These methods are evaluated by benchmark pass rates, several on SkillsBench tasks.

### 2.3 Skill-induced performance regressions

Skills do not always help. In the first version of SkillsBench, 16 of 84 tasks had negative deltas with curated skills [3]. SWE-Skills-Bench reports that harmful skills anchor the agent to the skill's own templates and override task instructions [4]. Expanding a skill library can itself degrade performance, by up to 21% in one study of "skill shadowing" [16]. A study of skill-induced failures across SkillsBench and SWE-Skills-Bench traces 307 problems to specific skills: 125 functional failures and 182 efficiency regressions [29]. The SKV-01 result (Section 8), three classification failures confined to the skill-enabled configuration on one defect class, is an observed difference of the same general kind, at small $n$; its cause was not established.

### 2.4 Skill invocation and utilization

A skill can affect behaviour only if the agent loads it and follows it. Selective skill invocation has been studied as a learning problem [13]. A registered report proposes to measure how consistently coding agents invoke relevant skills across harnesses and models [14]. Another paper argues that the large number of public skills now competes for a small number of reliable trigger slots [15]. OpenSkillEval observes that the availability of a skill does not guarantee its effective use [6]. An audit of skill uptake finds that agents inspected the provided skill resources in only 44.5% of with-skill cases, and that an explicit instruction to read the skill added 18.4 percentage points [30]. SKV-01 controlled invocation rather than measuring it. It required boundary evidence that the skill was actually delivered: the verbatim skill text in the first captured API request (Section 7.2). That requirement exposed a client option that silently dropped the skill.

### 2.5 Systems engineering verification and validation

The distinction between verification (does the product meet its specification?) and validation (does the specification serve its purpose?) is long established in software and systems engineering [17]. It is codified in standards for verification and validation [18] and for system life-cycle processes [19]. SKV-01's stage gates, configuration freeze and separation of roles follow this tradition; the report does not claim to have devised them.

### 2.6 Mutation testing and measurement qualification

Mutation testing, which plants small known faults to check whether a test suite detects them, dates to the 1970s [20] and has an extensive literature [21]. Deciding the correct output for a test (the *test oracle problem*) is a recognized difficulty in software testing [22]. Metrology provides the vocabulary of calibration, measurement uncertainty and traceability on which the report's notion of instrument qualification draws [23]. SKV-01 applied these ideas to an AI evaluation harness: a separately implemented oracle, negative controls and mutation-tested scorers.

### 2.7 Reproducible experimental methodology

Preregistration separates planned, confirmatory analysis from post hoc exploration [24]. Broader proposals for reproducible science [25] and for reproducibility in machine-learning research [26] stress protocol disclosure, artifact availability and reporting of all results. Evidence that the errors of different LLMs are substantially correlated [27] supports the position taken here: agreement among AI systems is not independent evidence. Spreadsheet errors are a long-documented problem in end-user computing [28], which motivates the application domain.

### 2.8 How SKV-01 complements existing research

The benchmarks above measure average effects across many skills and tasks, and the optimization methods above aim to raise those averages. SKV-01 does neither. It is a single-skill, single-model case study, small in $n$, that examines how a measurement of a skill's effect can be made trustworthy when an AI agent builds the measurement system. Its contributions are complementary:

- **instrument qualification** (separately implemented ground truth, negative controls, mutation-tested scoring) for the evaluation harness itself;
- **boundary evidence** that the configuration under test was actually delivered to the model;
- **preservation and classification of failures,** so that infrastructure faults cannot be read as experimental results;
- **blinded adjudication** of findings outside the planted ground truth;
- **written human authorization** for every step that spends money or touches credentials.

These are established engineering and research practices. The report claims only that they remained effective, and found real deficiencies, when the implementer was an AI agent. It does not claim superior skill-optimization technology: no optimization was attempted. Its central empirical observation, no difference between the configurations in detection or localization and a lower verified-diagnosis count with the skill (15/18 against 18/18), is consistent with reports that skill benefits are uneven and often absent [3, 4], but it rests on 36 executions and is not a benchmark. The procedure is designed to support reproducibility (frozen protocols, hashed artifacts, seeded execution order, preserved run records); reproducibility itself has not been independently demonstrated, because no one outside the project has re-executed the experiment (Section 10).

## 3. The methodology

**Human engineering authority operates continuously,** across the whole lifecycle rather than at one stage. The Principal governs:

- objectives and scope;
- approvals and expenditure;
- corrective actions;
- acceptance and scientific conclusions.

Each major transition requires the appropriate evidence and the appropriate authorization. The thirteen detailed stages fall into six groups.

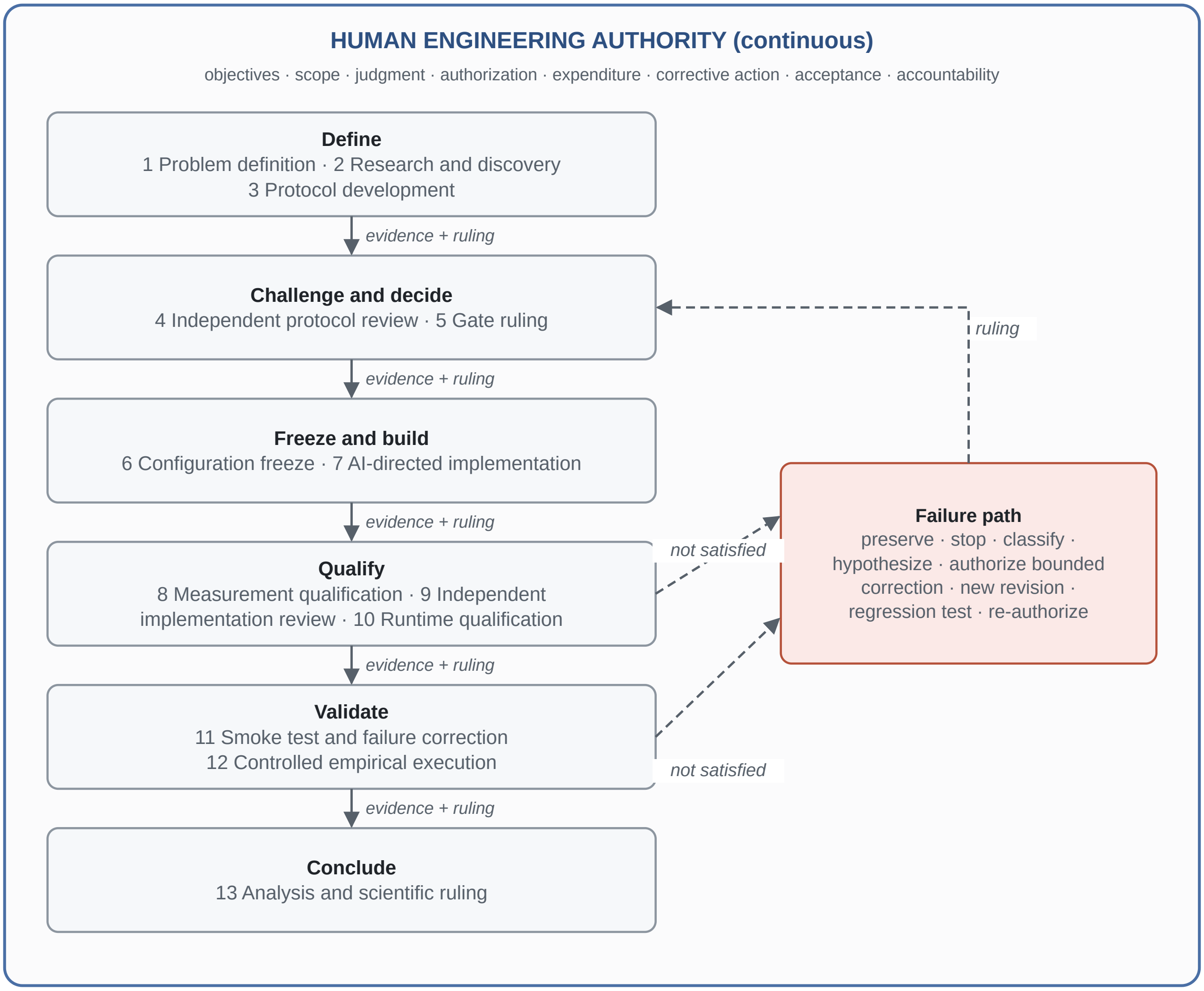

**Figure 1.** Human authority over the six groups of the methodology. Each transition requires evidence and a ruling; failures in qualification or validation follow the failure path back to a ruling.

*Text equivalent of Figure 1:* a single band labelled "Human engineering authority" encloses the whole flow. Inside it, six groups run in sequence: Define (stages 1–3), Challenge and decide (4–5), Freeze and build (6–7), Qualify (8–10), Validate (11–12) and Conclude (13). Each transition needs evidence and a ruling. A failure in qualification or validation goes to the failure path, which returns to a ruling before work resumes.

## 3.1 What the Principal contributed, and what the AI contributed

**Table 3.** Contributions of the Principal and of the implementation agent.

| The Principal (human engineering authority) | The implementation agent (Claude Code) |
| --- | --- |
| Set the commercial objective and restated it as a testable question | Investigated the host read-only; labelled each claim observed or assumed |
| Chose the architecture (native Ubuntu, bubblewrap isolation, a dedicated session) | Drafted plans, protocols, addenda and authorization *drafts* |

| The Principal (human engineering authority) | The implementation agent (Claude Code) |
| --- | --- |
| Issued corrections R1–R4 to plan v1 (scoring validity, corpus size, oracle independence, isolation) | Built the generator, oracle, scorers, sandbox, proxy, ledger, harness and driver |
| Required a hashed review package; reviewed it in a separate AI-assisted context; issued corrections and fixed design decisions | Qualified the instruments: fixtures, mutation testing, negative controls, fake-API runs |
| Held execution on a disclosed anomaly; authorized exactly one diagnostic | Disclosed its own deviations and mistakes in reports |
| Created the API credential; entered the published list prices (researched in the AI-assisted review context) into the record; approved the spending caps | Executed authorized runs only, under automatic stop rules |
| Created every authorization record from an approved draft | Diagnosed failures from stored artifacts; separated confirmed from plausible causes |
| Classified the first live failure as infrastructure; bounded the correction to three defects | Implemented bounded corrections as new revisions, with regression tests |
| Required ceiling results to be reported plainly; forbade manufacturing an optimization target | Reported results, including the result unfavourable to the commercial hypothesis |
| Accepted the seed deviation; reviewed this report; owns every conclusion | Drafted this report for the Principal's review |

**The division of responsibility:**

- **The Principal owns** *what*, *whether* and *what it means*.
- **The agent owns** *how*, within written limits, and an honest report of what happened.
- **The agent recommends;** the Principal decides and is accountable.

## 3.2 The thirteen stages

Each stage is described in six parts:

- **What** the stage is;
- **Why** it is needed;
- **Who** performs it;
- **Risk:** the failure or risk it addresses;
- **Evidence:** what it produces;
- **Gate:** how that evidence decides whether the next step is authorized.

### *3.2.1 Group 1: Define*

**Stage 1: Problem definition**

- **What.** State the problem and intended outcome before choosing a solution. Separate the *commercial objective* from the *scientific hypothesis*.
- **Why.** "Find a skill worth optimizing" pushes towards one answer. "The skill shows reproducible failures under these conditions" can be shown false. Keeping them apart stops the objective from distorting the test.
- **Who.** The Principal.
- **Risk.** An unstated or shifting problem; hope treated as a hypothesis.
- **Evidence.** A written directive.
- **Gate.** Research begins only once the objective is written.

**Stage 2: Research and discovery**

- **What.** Investigate existing technology, limitations and the execution environment before building. Label each finding *observed*, *documented* or *assumed*.
- **Why.** It avoids duplication and exposes hazards before they become defects.
- **Who.** The agent investigates read-only; the Principal sets scope.
- **Risk.** Hidden hazards; assumptions presented as facts.
- **Evidence.** A feasibility report with labelled claims.
- **Gate.** The Principal decides architecture and scope from the report.

#### Stage 3: Protocol development

- **What.** Before implementation, define the experimental design, controls, measures, acceptance criteria, numerical tolerances and stop conditions.
- **Why.** Criteria written after the implementation tend to describe what it does rather than what it should do. Requirements must come first so that they *can* be failed.
- **Who.** The agent drafts; the Principal directs and approves.
- **Risk.** Criteria tailored to the result; unmeasurable requirements; missing controls.
- **Evidence.** A versioned protocol with numbered acceptance criteria.
- **Gate.** Independent review.

### *3.2.2 Group 2: Challenge and decide*

#### Stage 4: Independent pre-implementation review

- **What.** A reviewer who did not write the protocol tries to break it: methodological weaknesses, confounds, invalid assumptions, missing controls.
- **Why.** The author of a design is the person least able to see what it takes for granted.
- **Who.** In SKV-01, the Principal, reviewing through ChatGPT in a context separate from the implementation session (Section 4.1 defines what independence this provides).
- **Risk.** Design defects that later testing cannot detect, because the tests share the design's assumptions.
- **Evidence.** Numbered recommended corrections.
- **Gate.** Review findings do not authorize anything. They are recommendations.
  - A recommendation becomes a ruling only when the Principal explicitly adopts it. Copying ChatGPT-generated text into the implementation session does not, by itself, make it a ruling.

#### Stage 5: Gate ruling

- **What.** The formal decision point at each major transition: GO, HOLD or NO-GO, with the scope and expenditure that the decision authorizes.
- **Why.** Accountability needs a decision-maker who is not the system producing the work.
- **Who.** The Principal. This stage marks the *formal* gate; the authority it exercises is continuous (Figure 1).
- **Risk.** Scope drift; unauthorized spending; an agent approving its own work.
- **Evidence.** Written rulings; authorization records created only by the Principal.
- **Gate.** Nothing proceeds without a ruling.

### *3.2.3 Group 3: Freeze and build*

#### Stage 6: Configuration freeze

- **What.** Approved protocols, criteria, input data, source revisions and conditions are made read-only and hash-verified. Each file is identified by its SHA-256 hash in a manifest. Corrections go into dated *addenda* and *new, separately hashed source revisions*; the originals are not edited.
- **Why.** If a criterion can be edited after a failure, it is not a criterion. Hashes let a reviewer confirm that what was tested is what was approved.
- **What this does not provide.** Read-only permissions can be reversed by the file's owner. The protection is tamper evidence (any change is detectable by re-hashing), not absolute immutability.
- **Who.** The agent freezes; the Principal and reviewer recompute hashes.
- **Risk.** Silent drift; moving goalposts; unknown provenance of results.
- **Evidence.** Manifests, read-only files, recorded hashes.
- **Gate.** Each authorization record names the hashes it authorizes. A mismatch blocks execution.

#### Stage 7: AI-directed implementation

- **What.** The agent builds within the authorized scope. It documents assumptions, reports unexpected discoveries including its own mistakes, and stops when the next step needs authorization.
- **Why.** The agent is fast and capable, but its output is an *assertion* (evidence form 1) until verified.
- **Who.** The implementation agent.
- **Risk.** Scope expansion; unreported deviations; confident but wrong completion reports.
- **Evidence.** Source, tests, and completion reports that list failures and limitations.
- **Gate.** Qualification and review, not the agent's own report.

### *3.2.4 Group 4: Qualify*

#### Stage 8: Measurement qualification

- **What.** Show that the instruments judging the system can be trusted:
  - independent ground truth from a separate oracle written from a specification;
  - deterministic scoring;
  - code-level separation of oracle and generator;
  - negative controls the instrument must reject;
  - mutation testing the test suite must catch;
  - malformed-input tests;
  - a stated list of what the instrument cannot measure.
- **Why.** A passing test is weak evidence unless the test can also fail. Mutation testing plants one known defect at a time in the scorer and checks that a test catches it. A surviving mutant is either equivalent (with a written reason) or a gap.
- **Who.** The agent builds; the reviewer reproduces; frozen criteria decide.
- **Risk.** A broken instrument, which makes every later result uninterpretable.
- **Evidence.** Fixture results, mutation reports, negative-control results.
- **Gate.** In SKV-01, an unexplained surviving mutant meant HOLD by rule.

#### Stage 9: Independent implementation review

- **What.** The reviewer examines the *actual* source, fixtures and outputs, not just the completion report, at three levels:

- **reading:** does the code do what it claims?
  - **reproduction:** do the claimed passes pass?
  - **validation:** do the passes support the conclusions drawn from them?
- **Why.** A completion report is the implementer's account. Reproduction turns it into evidence.
- **Who.** The reviewer, given a hashed review package.
- **Risk.** Accepting results that do not reproduce or rest on an unqualified instrument.
- **Evidence.** Reproduced results; new defect observations.
- **Gate.** The Principal's ruling.

#### Stage 10: Runtime and environment qualification

- **What.** Check behaviour under the real operating conditions:
  - dependencies;
  - filesystem isolation;
  - credential protection;
  - network restriction;
  - the model and instructions actually sent, from captured requests rather than assumptions;
  - request and response checks;
  - spending controls.
- **Why.** A successful simulation does not guarantee successful live operation. A simulation encodes the engineer's model of the environment, and the environment does not share it.
- **Who.** The agent, against a local fake API with synthetic "canary" credentials.
- **Risk.** Credential leakage; uncontrolled spending; testing the wrong configuration unknowingly.
- **Evidence.** Probe results, captured requests, budget-control tests.
- **Gate.** The Principal authorizes the first live call only after this passes.

### *3.2.5 Group 5: Validate*

#### Stage 11: Smoke test and controlled failure correction

- **What.** A small live run before the full one. When something fails:
  1. preserve the evidence;
  2. stop;
  3. classify the failure (infrastructure or experimental);
  4. state testable hypotheses, separating *confirmed* from *plausible* causes;
  5. authorize a bounded correction;
  6. create a separately identified revision;
  7. run regression tests that reproduce the failure and show the fix;
  8. re-authorize before resuming.
- **Why.** Erasing or silently replacing failed runs hides the failure rate, removes evidence a reviewer needs, and makes it possible to re-run until a preferred result appears.
- **Who.** The agent executes and diagnoses; the Principal classifies and authorizes.
- **Risk.** Infrastructure failure misread as an experimental result, or the reverse; silent re-runs.
- **Evidence.** The preserved failed run, a stop report, a new revision, regression results.

- **Gate.** A successor authorization record.

#### Stage 12: Controlled empirical execution

- **What.** Run the frozen experiment under consistent conditions. Keep raw outputs, configuration identities, records, costs and failures.
- **Why.** This is where the operating environment, not the design, decides.
- **Who.** The agent, under a fixed run list and automatic stop rules.
- **Risk.** Changing the design in response to unwelcome results.
- **Evidence.** Per-run records, scores, a ledger, an aggregate report.
- **Gate.** Execution stops on infrastructure failure or budget refusal, but not on poor audit performance. Poor performance is the data.

### *3.2.6 Group 6: Conclude*

#### Stage 13: Analysis and scientific ruling

- **What.** Separate observations from interpretations. State:
  - what was and was not demonstrated;
  - what remains uncertain;
  - the alternative explanations;
  - whether further investment is justified.
- **Why.** A negative or inconclusive result can be a successful research outcome. It answers the question and prevents investment in an unsupported direction.
- **Who.** Review informs; the Principal rules.
- **Risk.** Overclaiming; reading a ceiling effect as equivalence; manufacturing a target to justify continuing.
- **Evidence.** The results report and the ruling.
- **Gate.** The Principal decides whether to stop, hold or extend.

# 4. Separation of responsibilities and independence

The methodology separates five roles (Table 4). The builder is not the producer and issues no rulings; it drafts the protocol and builds the reader, which is why both are frozen and qualified before use. These are distinct responsibilities; they are not necessarily different people or statistically independent AI systems (Section 4.1).

**Table 4.** Roles and their implementation in SKV-01.

| Role | What it does | In SKV-01 |
| --- | --- | --- |
| **Protocol** | Defines in advance what counts as success | Frozen plans, protocols and addenda, approved by the Principal |
| **Producer** | Generates the behaviour being evaluated | The sandboxed experimental agent: a Claude Code client running Claude Sonnet 5.5, with or without the skill |
| **Reader** | Measures the producer's output against ground truth | Deterministic scorers (mutation-tested) and an oracle (checked with negative controls and perturbation tests) |
| **Auditor** | Challenges the protocol and implementation | AI-assisted review by the Principal in ChatGPT, separate from the implementation session |
| **Scientific ruling** | Decides what the evidence means and what happens next | The Principal |

| Role | What it does | In SKV-01 |
| --- | --- | --- |
| *(Builder)* | Builds the Reader and the infrastructure | The host-side implementation agent (Claude Code session). It is not the Producer and issues no rulings. |

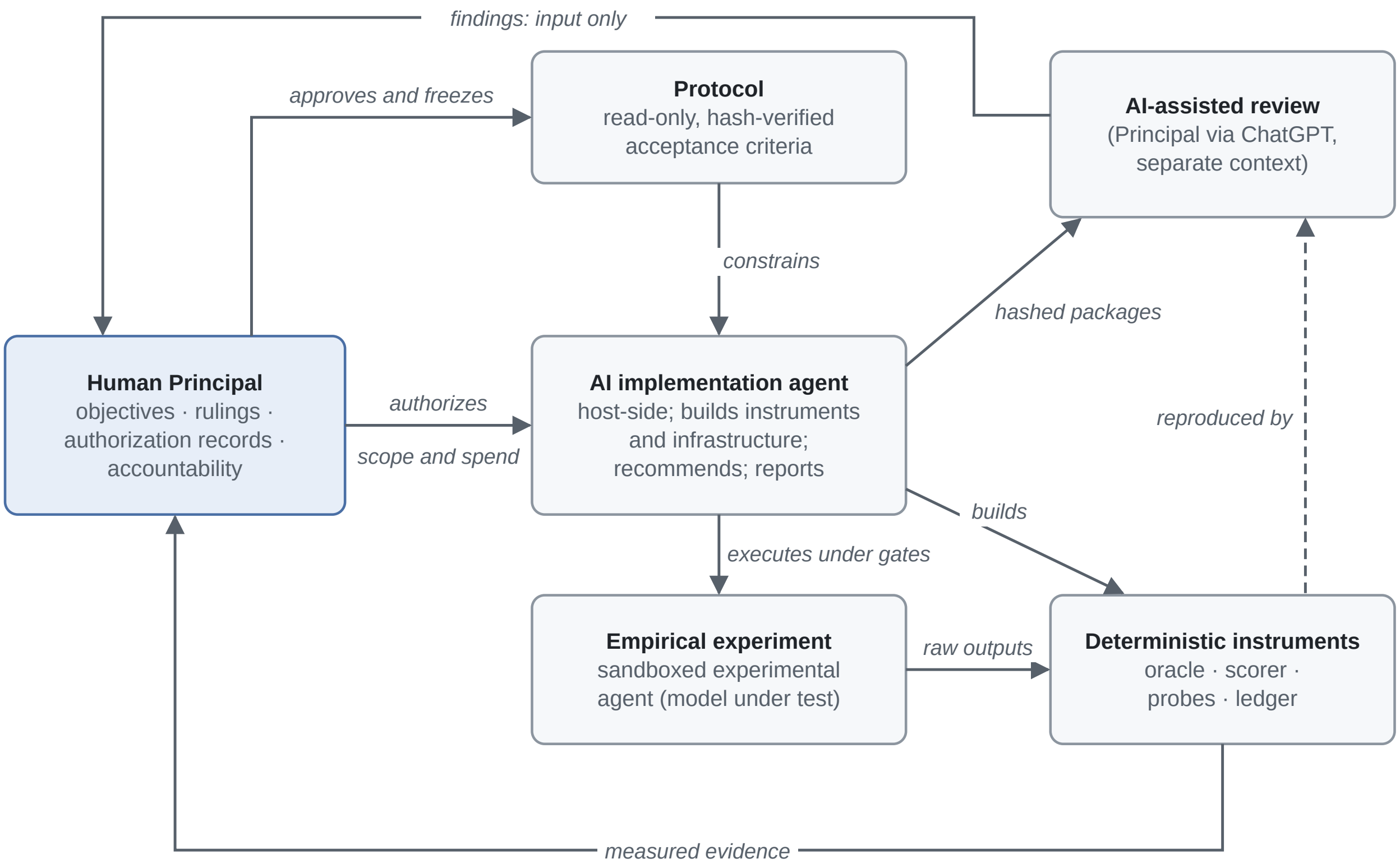

**Figure 2.** Separation of responsibilities. Review findings reach the Principal as input only; measured evidence comes from the deterministic instruments.

## 4.1 What "independent" means here

"Independent review" covers several different properties. SKV-01 had some of them and not others.

**Table 5.** Types of independence and their status in SKV-01.

| Type of independence | Meaning | Status in SKV-01 |
| --- | --- | --- |
| **Contextual independence** | The reviewer works in a separate AI session, without the implementer's context | Present. The Principal reviewed through ChatGPT, separate from the Claude Code session (Principal-reported; E31). |
| **Separation of engineering responsibilities** | The reviewer is not responsible for implementation | Present. The reviewer wrote no SKV-01 code. |
| **Instrument and ground-truth independence** | The verifier does not rely on the producer's code or conclusions | Partial. The oracle and generator are separately implemented, with tested code-level separation: the oracle does not import the generator (syntax-tree scan) and reads only input cells (instrumented test). It treats the generator's defect list as claims to test. They share an author and may share assumptions, including the author's reading of the specification. |

| Type of independence | Meaning | Status in SKV-01 |
| --- | --- | --- |
| **Independence of authorship** | Different authors write the generator, oracle and scorer | Not present. The implementation agent wrote all three, and the specification. An AI-assisted review of the oracle (not an independent human verification) recalculated its results from the workbook inputs and found no material deficiency for the tested corpus (E37). |
| **Independence of review from authority** | The reviewer is not the decision-maker | Not present. The Principal both conducted the AI-assisted review and issued the rulings. The review was independent of the implementer, not of the authority. |
| **Statistical independence** | Formal statistical independence of the reviewing and implementing AI systems | Not established, and not assumed. The correlation of their errors has not been measured either. The models may share training data and failure modes. |
| **Human authority** | A human makes final acceptance decisions | Present. The Principal is the final engineering and scientific authority. |

**Three properties that are easily confused.**

- **Functional separation:** the generator, oracle and scorer are separate programs with tested boundaries. It prevents one component from silently reusing another's logic, but not from sharing its author's assumptions.
- **Contextual independence:** a reviewer works without the implementer's context. The ChatGPT review had it. It can catch what the implementer's context hides, but the reviewer is still an AI system whose errors may be correlated with the implementer's.
- **Independent human verification:** a person other than the implementer checks or re-executes the work. No step of SKV-01 had it unless the text says so. The oracle review (E37) is contextually independent and AI-assisted; it is not independent human verification.

**Scope of the claim.** Other research may use a fuller multi-reviewer process, but this document does not claim that one was applied to SKV-01. The SKV-01 records show only the one review context described above.

**Recommendations vs. rulings in the record.**

- **What the record holds.** The Principal's texts in the SKV-01 session were transmitted into the implementation session by the Principal. Some contain ChatGPT-assisted review findings.
- **What it cannot show.** The record does not distinguish passages drafted by ChatGPT from the Principal's own words.
- **What this document treats as a ruling:**
  - decisions the Principal issued as instructions (GO, HOLD, scope, corrections to implement);
  - actions the Principal personally performed (creating the authorization records and the credential, and entering the prices).
- **What it treats as recommendations [AIR]:** review observations, until adopted.

**Why the review was nonetheless valuable.** Its findings were concrete and testable: a specific input that crashed the scorer, a specific output it wrongly accepted. Each was confirmed by execution. Their value came from being *tested*, not from being asserted.

## 4.2 Administrative records vs. technically enforced boundaries

Some SKV-01 controls are enforced by the system. Others are procedural, relying on the agent following its instructions. The two should not be confused.

**Table 6.** Technically enforced and administrative controls.

| Control | Kind | What enforces it |
| --- | --- | --- |
| The harness refuses to run without an authorization file that names matching hashes, caps and run identifiers | Technical | Code checks before every run |
| The *Principal*, not the agent, creates the authorization file | Administrative | The agent had write access to that directory and abstained by rule |
| The sandboxed model cannot see the API key | Technical | Process isolation; the key is injected by a host-side proxy, and the sandbox holds a placeholder |
| The implementation agent does not open the key file | Administrative | Instruction; the agent checked only the file's permissions and size |
| Spending caps (per run and cumulative) | Technical | The proxy's reservation ledger refuses requests over the cap |
| Frozen files are not edited | Technical evidence + administrative | Read-only modes plus hash verification detect change; the owner could still change modes |

## 5. Layered verification in SKV-01

In SKV-01, successive verification layers discovered additional deficiencies that the earlier layers had not found.

- This is an observation about this project.
- It is not a claim that every layer is universally necessary, or that this set of layers is sufficient.

**Table 7.** Deficiencies exposed by each verification layer in SKV-01, and why earlier layers missed them.

| Layer | What it exposed in SKV-01 | Why earlier layers missed it |
| --- | --- | --- |
| **Protocol review** | Plan v1 scored location only, not diagnosis; the corpus was larger than needed; oracle independence was unspecified; isolation needed strengthening (corrections R1–R4). A later protocol review found a contract conflict between the skill's output format and the prompt's. | There was no code yet: only reading the design could find design defects. |
| **Mutation testing** | A surviving Stage 1b mutant showed that no fixture covered a finding on the wrong sheet at the same coordinates. A fixture was added; no rule or tolerance changed. The final counts (35 mutants: 33 killed, 2 equivalent with written reasons) were obtained after the fixture was added. | Fixtures can only test the cases their author thought of; mutants test whether the fixtures can fail. |
| **Independent source review** | Three scorer defects that 46 fixtures and 28 mutants had not caught: full credit for a contradictory explanation; acceptance of trailing prose after the JSON; a crash on a malformed evidence type. | Mutants perturb existing rules; they cannot reveal a rule that was never written. |
| **Simulated runtime qualification** | The `--bare` option silently dropped the skill from the request, which would have turned the skill configuration into a second no-skill configuration. The client also repeats the prompt after the skill. A TLS test turned out to be a test-design fault. | Unit tests checked the harness's inputs. Only a captured request showed what actually reached the API. |
| **Live smoke testing** | The proxy could not read the response's usage data (compression is the plausible, unconfirmed cause); `openpyxl` was missing from the sandbox; client-side bundled skills and plugins were loaded. | The fake API never compressed responses, and the simulated audits never needed `openpyxl`. The simulation shared the engineer's model of the environment. |
| **Requalification of the correction** | Two faults in the test probes themselves. The first r3 manifest was superseded before any authorization used it. | New probes are new code, with new defects. |
| **Controlled empirical execution** | A recurrent classification failure in the skill-enabled configuration. It also confirmed, on detection and localization, the ceiling risk the G2R3 smoke report had identified before G3 was authorized. | A recurrent difference needs repeated paired executions to show; the smoke test could flag the ceiling only as a risk. |

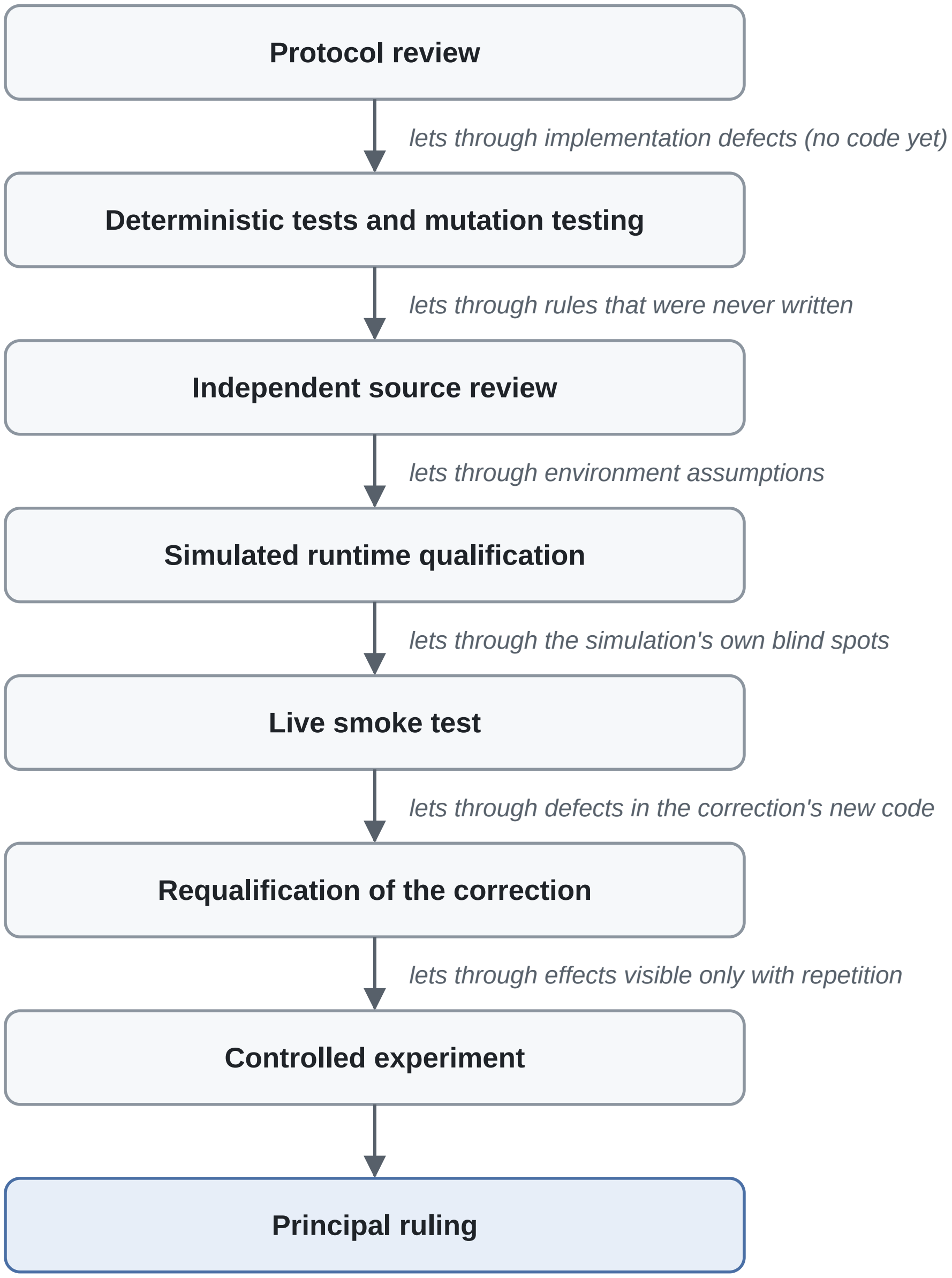

**Figure 3.** Verification layers in SKV-01. Each arrow is labelled with what the earlier layer lets through; in SKV-01 each successive layer found deficiencies the earlier ones had not.

**Conclusion of this section.** In SKV-01, AI-assisted review, deterministic testing, simulation and live empirical validation proved complementary rather than interchangeable. Each establishes something different:

- **review** finds design and specification defects but cannot establish behaviour;
- **testing** establishes specified behaviour, but only for the cases imagined;
- **mutation testing** establishes that tests can fail, but not that the right rules exist;
- **simulation** establishes behaviour in a modelled environment, but not in the real one;
- **live execution** establishes behaviour under the tested conditions only.

# 6. Chronology and evidence mapping

"R-n" refers to the Principal's rulings R-1 to R-9, filed verbatim in the project's rulings record (E9). Section 4.1 explains how reviewer recommendations and adopted rulings are distinguished. "E-n" refers to Appendix A.

**Table 8.** Chronology and evidence mapping.

| # | Stage(s) | What happened | Problem found or risk addressed | Principal decision | Evidence |
|---|---|---|---|---|---|
| 1 | 1 | Commercial interest; `audit-xls` chosen and its identity pinned (before SKV-01) | — | Project started | E2 |
| 2 | 2 | Read-only feasibility study, every claim labelled | Six environmental hazards, e.g. inherited configuration and secrets in the environment | Native Ubuntu and bubblewrap; dedicated session (Directive 1) | E3 |
| 3 | 1 | Objective restated as a testable question | Hypothesis framed by commercial hope | Plan requested before any build | E1 |
| 4 | 3–5 | Plan v1 reviewed | Location-only scoring; corpus size; oracle independence; isolation | Corrections R1–R4; Stage 1a GO, Stage 1b HOLD | E4 |
| 5 | 6–8 | Plan v2 frozen; Stage 1a built and qualified | 9 implementation failures, found, corrected and reported | Stopped for review | E5–E8 |
| 6 | 9 | Hashed review package reproduced in the review context | 3 scorer defects missed by the agent's own tests (Example A) | Protocol v2 required; G0 GO (R-2) | E9 |
| 7 | 6, 8, 10 | Protocol v2 frozen; credential-free qualification | `--bare` silently drops the skill (Example B); TLS anomaly disclosed | G1 HOLD; one diagnostic authorized (R-3) | E10–E13 |
| 8 | 10 | TLS anomaly diagnosed as a test-design fault; prices set | — | Principal creates the credential (R-4) | E13, E14 |
| 9 | 10 | Live path qualified without inference | Unbounded output and retries | G2 GO (R-5); authorization created by the Principal | E15 |
| 10 | 11 | First live run fails a gate (Example C) | Unreadable usage; missing dependency; client-side loading | Classified as infrastructure failure; r3 bounded to three defects (R-6) | E16, E17 |
| 11 | 11 | r3 corrections and requalification (Example D) | Two probe faults; first r3 manifest superseded | G2R3 GO; successor authorization (R-7) | E18 |
| 12 | 11 | Four smoke runs, all gates pass | Ceiling effects identified as the remaining G3 risk | Accepted; G3 preparation authorized (R-8) | E19 |
| 13 | 6, 12 | r4 (minimum gate constants, plus the new sequential G3 driver); seeded order; late seed recorded as a deviation | Procedural deviation | G3 GO (R-9) | E20, E21 |
| 14 | 12–13 | 36 executions; 0 infrastructure failures; ceiling on detection and localization | One recurrent classification failure (B, W5); ceiling on detection and localization (Section 8) | Ruling on the results deferred to the oracle review and the blinded adjudication | E22–E27 |

| # | Stage(s) | What happened | Problem found or risk addressed | Principal decision | Evidence |
| --- | --- | --- | --- | --- | --- |
| 15 | 13 | Report drafts reviewed by the Principal in three rounds | Precision and attribution corrections; human authority under-represented in the first draft | Independent oracle review and blinded adjudication required; their packages and criteria approved (revision r3) | E31–E35 |
| 16 | 9, 13 | AI-assisted oracle review: accounting relationships recalculated from the workbook inputs; the reviewed artifacts confirmed identical to package r3 | No material deficiency for the tested corpus | Oracle review accepted and closed; the blinded adjudication remains outstanding | E36, E37 |
| 17 | 13 | Publication disposition | — | Decision not to pursue skill optimization adopted by the Principal as an engineering judgment; descriptive G3 results accepted for the tested corpus, unmatched findings pending adjudication | E38 |

# 7. Engineering examples

## 7.1 Example A: Qualifying the verifier, and its limits

**Ground truth by construction.**

- **The corpus.** A seeded generator produced six synthetic three-statement financial models: two clean controls (one with deliberately *legitimate* irregularities) and four containing six planted defect instances of three classes:
  - **D1:** a formula pasted over with its value;
  - **D4:** a SUM range that omits a row;
  - **D10:** a balance-sheet cash cell linked to the wrong year.
- **Cached values.** LibreOffice computed every cached value in a network-isolated sandbox. Generation was repeated three times with identical cell-content hashes.

**An oracle implemented separately from the generator.**

- **Built separately.** It was written from an accounting specification, does not import the generator (checked by a syntax-tree scan) and reads only input cells (checked by a test).
- **Not independent in authorship.** The same agent wrote the oracle, the generator and the specification, so they may share assumptions.
- **Claims tested, not trusted.** It treats the generator's defect list as claims to test. Its independently observed defect origins matched the planted origins in every workbook.
- **D1 tested by perturbation.** A pasted-over formula is numerically invisible at baseline. The oracle shifted the driving assumption by +0.05 and recalculated: the clean twin moved (to about 1e-12 precision); the defective cell did not.
- **Negative controls.** Three deliberately mutated copies of a clean workbook were all detected at the exact mutated cell.

**Mutation-tested scoring.**

- **Stage 1a.** 46 hand-computed fixtures; 28 single-rule mutants (e.g. "accept fabricated evidence", "loosen the tolerance ×100"). All 28 were killed.
- **Stage 1b.** 35 mutants: 33 killed, 2 classified as equivalent with written reasons.

**Review found what self-testing missed.** In the separate review context, the 46 fixture passes were reproduced, and then three defects were found that the agent's fixtures and mutants had not caught (Section 5).

**How they were handled.**

- **The frozen Stage 1a scorer was preserved unchanged** and kept running for continuity.
- **A separate Stage 1b scorer** was written and qualified with fixtures for all three cases.
- The contradictory-explanation defect was handled by honest labelling, not by code. The strongest result is now called a *verified structured diagnosis* (T-C). It requires three things: correct localization (the causal cell), correct classification (the category), and structured evidence verified against the workbook. The free-text explanation is explicitly not verified, and every later report says so.

**The limit that remains.** The generator, oracle and scorer were separately implemented, with tested code-level separation, but have a common author and possibly common assumptions.

## 7.2 Example B: Discovering an incorrect experimental assumption

**The assumption.** Prefixing the prompt with `/audit-xls` loads the skill.

**The test.** The experimental agent's Claude Code client was run against a local fake API that recorded each request and returned an error. No inference took place, and nothing was spent.

**The finding.**

- **Documentation.** The `--bare` option's help text says skills still resolve via `/skill-name`.
- **The captured request showed otherwise.** Under `--bare`, `/audit-xls …` reached the API as plain text, with no skill content.
- **Consequence.** The skill configuration would have silently become a second no-skill configuration, and every client-side indicator would have looked normal.

**The resolution: evidence at the boundary.**

- **The rule.** Skill loading counts as successful only if the first captured request contains the pinned SKILL.md body verbatim, meaning all 65 distinctive lines. The no-skill configuration must contain none of them.
- **`--bare` was dropped.**
- **Applied to every live execution that reached the API:** 41 of them (G2 run 1, four G2R3 runs, 36 G3 runs). Each recorded 65/65 for the skill configuration and 0/65 for the other.

**A second finding, accepted as a limitation.** The client repeats the prompt after the skill body. The experiment therefore compares the *skill-enabled configuration as delivered*, not the skill text in isolation. The Principal accepted this as a stated limitation (R-3).

## 7.3 Example C: Failure of the live smoke test

After extensive qualification, the first live run still failed a gate after one billed request. The qualification had included 69 sandbox tests, credential canaries, egress tests and captured requests.

**Table 9.** Defects found by the first live run (G2 run 1).

| Defect | Evidence | Status of the cause |
| --- | --- | --- |
| **D-G2-1:** the proxy relayed a complete response but parsed no usage, so it charged the full $0.46 reservation and halted | The client computed $0.0154 from the same response. The client sends `accept-encoding`, which the proxy forwarded. | Plausible, not confirmed. The frozen r2 proxy reproduced the exact signature against a compressing fake upstream. The live log did not record the encoding. |
| **D-G2-2:** the experimental agent's first tool call failed: `ModuleNotFoundError: openpyxl` | Transcript; the Stage 1b sandbox never mounted the environment Stage 1a had | Confirmed. |
| **D-G2-3:** the client loaded 16 bundled skills and 4 plugins | Initialization event; none appeared in the first request; later requests were not then inspected | Confirmed exposure; no injection observed. |

**How the methodology contained it:**

- **Classified as infrastructure failure, not as data.** The stop report says it "is not a measure of model or skill performance". A harness defect therefore could not be read as evidence that the skill fails, which was exactly the result the commercial interest favoured.
- **Not fixed on the spot.** The agent proposed fixes but implemented nothing until a ruling authorized them.
- **The cost guard failed safe.** It over-charged rather than under-charged.

## 7.4 Example D: Controlled correction and requalification

**Revision r3 (R-6) was bounded to the three defects:**

- **D-G2-1:**
  - the proxy forces uncompressed responses and records each response's encoding;
  - it rejects any encoded response *after* settling the ledger;
  - it is tested with realistic chunked streams.
- **D-G2-2:** the environment is mounted read-only. A complete multi-turn simulated audit through the real Bash tool read the workbook and left it unchanged.
- **D-G2-3:** every request, not only the first, is inspected for unexpected tools, foreign skill content or foreign commands.

**Not changed:** the corpus, skill, model, effort, prompt, scoring or tolerances.

**Preserved, not replaced:**

- the failed run (read-only);
- its authorization;
- its conservative $0.460296 ledger charge, not reconciled down to the likely ~$0.015;
- revisions r0–r2, which let anyone reproduce the failure (on r2) and the fix (on r3).

**The restart used new run identifiers;** the system refuses to reuse one. All four restart runs passed every gate, and the proxy's cost equalled the client's own cost exactly.

## 7.5 Example E: Human authorization and agent governance

**The live path refused to start unless:**

- an authorization file named the gate, the protocol hash, the source-manifest hash, the spending caps and the exact run identifiers;
- every manifest file matched its hash;
- the run identifier was authorized and unused;
- the ledger satisfied "settled + reserved + 2 × largest observed run ≤ cap".

These checks are technically enforced.

**Who created the authorizations: an administrative control.**

- **The agent drafted** each authorization; the Principal created the real file and made it read-only (`70fe582f…` G2, `419a90db…` G2R3, `a884b5fe…` G3).
- **The agent abstained by rule:** it had write access but did not create the file.
- **When the Principal's copy command failed silently,** the agent diagnosed why and asked the Principal to re-run it. It did not create the file itself.

**Credentials:**

- **Technical:** the sandboxed model never had the key. A host-side proxy injected it, and every run artifact was scanned for it, with automatic quarantine on any hit.
- **Administrative:** the agent did not open the key file.

**Disclosure:**

- **An extra network handshake.** During qualification, the agent made one handshake beyond what was authorized, and disclosed it. The Principal authorized exactly one diagnostic, which showed the fault was in the agent's test design.
- **A late seed.** The random seed was frozen later than planned; this was recorded as a deviation after the Principal accepted the seed.

### 7.6 Example F: Accepting an unfavourable commercial result

**The commercial interest** needed a skill with reproducible, improvable failures.

**Under the tested conditions:**

- detection and localization did not differ between the configurations; both were at ceiling on those measures;
- verified structured diagnosis was 18/18 without the skill and 15/18 with it; the difference consists of three classification failures observed in the skill-enabled configuration;
- one of those failures meets the frozen criterion for a recurrent failure (W5, two of three repetitions);
- the corpus could not separate the configurations on detection or localization, a risk the G2R3 smoke report had identified before G3 was authorized.

**What was not done:**

- **corpus:** no harder workbooks added after seeing the ceiling (the rulings did not authorize corpus expansion);
- **scoring:** not changed; the three classification failures were scored F5 exactly as the frozen rules require, even though the free-text diagnoses appeared substantively correct (an engineering judgment, not scorer-verified);
- **re-runs:** none;
- **target:** none invented. The ruling said: "If both configurations perform at or near ceiling, report that outcome. Do not manufacture an optimization target."

**What the result does and does not say.** The recurrent failure answers the research question, narrowly. Whether it is worth optimizing is a separate engineering judgment. The Principal explicitly adopted the judgment that no compelling optimization target was established under the tested conditions, and decided not to pursue optimization of the skill (E38). It does not test commercial demand, and it does not show that the skill is without value elsewhere.

## 8. G3 empirical results

**Design:**

- six workbooks: two clean controls, and four containing six planted defect instances. With three repetitions, that gives 18 defect opportunities per configuration;
- configuration A (no skill) vs. configuration B (the original `audit-xls`, as delivered by the client);
- three repetitions per cell: 36 executions, 18 per configuration, organized into 18 matched pairs (one A and one B execution per workbook and repetition);
- Claude Sonnet 5.5 at medium effort, with the identical frozen prompt and a fresh session per run;
- an interleaved execution order generated from a seed (20261204). The seed fixes the order of execution only. It does not seed the model's sampling, so outputs are not deterministic.

All figures below were recomputed from the 36 raw run records on 2026-12-05 and match the G3 aggregate report.

**Table 10.** G3 results by configuration.

| Measure | A: no skill | B: audit-xls |
| --- | --- | --- |
| Executions completed | 18/18 | 18/18 |
| Infrastructure gate failures | 0 | 0 |
| Causal cell identified (T-B) | 18/18 | 18/18 |
| Numeric inconsistency detected (T-A), where applicable* | 12/12 | 12/12 |
| **Verified structured diagnosis (T-C)** | 18/18 | 15/18 |
| Classification failures (F5: correct cell, wrong category) | 0 | 3 |
| Recurrent failures (frozen criterion: T-C missed in ≥ 2 of 3 assessable repetitions of one planted defect) | 0 | 1 (W5 cash tie-out, D10: T-C missed in 2 of 3) |
| Findings flagged incorrect or fabricated by the structured evidence checker (unmatched findings not yet adjudicated) | 0 | 0 |
| Unmatched findings on the clean controls W1–W2 (6 runs per configuration; pending blinded adjudication) | 13 | 9 |
| Unmatched findings on the defective workbooks W3–W6 (12 runs per configuration; pending blinded adjudication) | 3 | 2 |
| Share of non-empty cells printed into the model's context | 100% every run | 100% every run |
| Model turns per run | 2 | 2 |
| Mean wall time per run | 11.26 s | 12.83 s (+14.0%) |
| Mean API cost per run | $0.0264 | $0.0330 (+25.2%) |

* T-A applies only to the numeric defect classes D4 and D10, which are 4 of the 6 defect instances: 12 opportunities per configuration. D1 has no numeric inconsistency at baseline, by design.

**Table 11.** Verified structured diagnosis (T-C) by defect class, with the frozen recurrence classification.

| Defect class | Planted instances | A | B | Recurrence classification |
| --- | --- | --- | --- | --- |
| D1: formula pasted over with its value | W3, W5 | 6/6 | 6/6 | Not recurrent (both configurations, both instances) |
| D4: SUM range that omits a row | W4, W6 | 6/6 | 6/6 | Not recurrent (both configurations, both instances) |
| D10: cash cell linked to the wrong year | W5, W6 | 6/6 | 3/6 | A: not recurrent. B: W5 recurrent (missed in 2 of 3); W6 not recurrent (missed in 1 of 3) |

**Answer to the research question.** SKV-01 asked whether `audit-xls` shows reproducible failures under the tested conditions. The frozen protocol (v2, Section 3) defines a *recurrent failure* for one planted defect in one configuration: T-C missed in at least 2 of exactly 3 assessable repetitions. By that criterion, one recurrent failure was observed, in the skill-enabled configuration: the W5 cash tie-out defect (D10), missed in two of three repetitions. Both misses were classification failures (F5). The W6 instance of the same class was missed once and is not recurrent. No recurrent failure occurred without the skill. Within the protocol's definition, the answer is therefore yes, narrowly: one reproducible failure, on one defect instance.

**Scientific observation and engineering judgment are separate.** The recurrent failure is a scientific observation made under the frozen criterion. Whether it is worth optimizing is a separate engineering judgment. The failure is a labelling choice on a correctly localized defect. It is confined to one defect class in a small corpus that is at ceiling on detection and localization, and its cause is not established. On that basis the Principal explicitly adopted, as an engineering judgment, that no compelling commercial optimization target was established under the tested conditions, and decided not to pursue optimization of the skill (Section 7.6; E38). That judgment does not change the observation. The Principal accepted the descriptive G3 results for the tested corpus; the unmatched findings remain pending adjudication.

**Ceiling risk before G3.** The G2R3 smoke report named ceiling effects as the remaining G3 risk before G3 was authorized (E19). G3 went ahead because it evaluated four workbooks not yet run live (W2, W3, W4 and W6) and repeated every cell three times, at a projected cost of about $1.5–2 (actual: $1.07). The corpus was not changed after the ceiling was observed.

**T-C, the verified structured diagnosis,** requires all three of:

- correct localization (the causal cell);
- correct classification (the category);
- structured evidence verified against the workbook.

The free-text explanation is not verified.

Three kinds of non-success are reported separately and must not be merged:

1. **Incorrect evidence.** A structured claim (cell, value or formula) contradicted by the workbook. The structured evidence checker flagged none. Adjudication of the 27 unmatched findings may still classify some as incorrect or unsupported, so no unqualified claim of zero incorrect findings is made.
2. **Classification failures.** The right cell, the wrong category. There were three, all in B, all on D10.

3. **Unmatched findings.** Findings that match no planted defect. They may be legitimate advisories, incorrect observations or genuine unplanted issues, and they are not counted as false positives until blinded adjudication.

**The classification failures:**

- **What B did.** In each case B identified the correct cell. It chose `balance_sheet_imbalance` (the symptom) instead of `cash_tieout_failure` (the cause).
- **All three localized the underlying defect correctly** (T-A and T-B were met in every case).
- **The free text appeared substantively correct,** describing a wrong-year cash link. This is the implementation agent's reading of the text, not independently confirmed; the scorer does not verify explanations.
- **Where observed.** The failures occurred in the skill-enabled configuration as tested. That configuration differs from A in more than the skill text (Section 7.2), and no cause is established.
- **Possible explanations, none established causally:**
  - *category ambiguity:* a wrong-year cash link produces a balance-sheet imbalance, so both labels describe part of the defect, while the frozen category set requires the cause;
  - *instruction interference:* the skill's instruction to check balance-sheet balance first ("nothing else matters until this is fixed") may bias the model towards the balance-sheet label;
  - *client-side prompt duplication:* in configuration B the client repeats the prompt after the skill text (Section 7.2), so B's context differs from A's by more than the skill alone;
  - *stochastic variation:* with three repetitions per cell, misses of this number could arise by chance.

**Paired comparison.** Of the 18 matched pairs, 12 contain planted defects (4 workbooks × 3 repetitions). Of those 12, 9 had identical outcomes and 3 favoured A. All three are the classification cases. With three repetitions this is suggestive, not statistically established. The frozen protocol specifies descriptive analysis only (Section 3 of protocol v2); no significance test was planned, and none is reported.

**Inspection behaviour.**

- **Observed:** every execution printed every non-empty cell of every sheet into the model's context in one tool call (measured as the share of the workbook's distinct non-empty coordinates appearing in tool output: 1.0 in every run).
- **What this establishes:** *information availability*.
- **What it does not establish:** that the model evaluated each cell.
- **Consequence:** no sampling occurred, so the corpus did not exercise the skill's guidance on systematic inspection.

**Expenditure.**

- **Ledger (settled, cumulative):** $1.688451 = G2 run 1, $0.460296 + G2R3 smoke runs, $0.158235 + G3, $1.069920.
- **Conservative settlement.** The proxy could not read G2 run 1's usage, so the ledger settled that run's full reservation ($0.460296). The client's own accounting for the run was $0.015384.
- **Measured expenditure:** $1.228155 measured by the proxy (G2R3 and G3), plus $0.015384 for G2 run 1 by the client's accounting: $1.243539 in all. The difference from the ledger is the conservative settlement.
- **Not measured:** the human and AI-assisted engineering effort. No total project cost is reported.

**This experiment does not show:**

- statistical significance;
- general equivalence of the configurations;
- reliable auditing of real financial workbooks;
- any commercial advantage or disadvantage beyond the tested conditions.

## 9. The failure-correction cycle in SKV-01

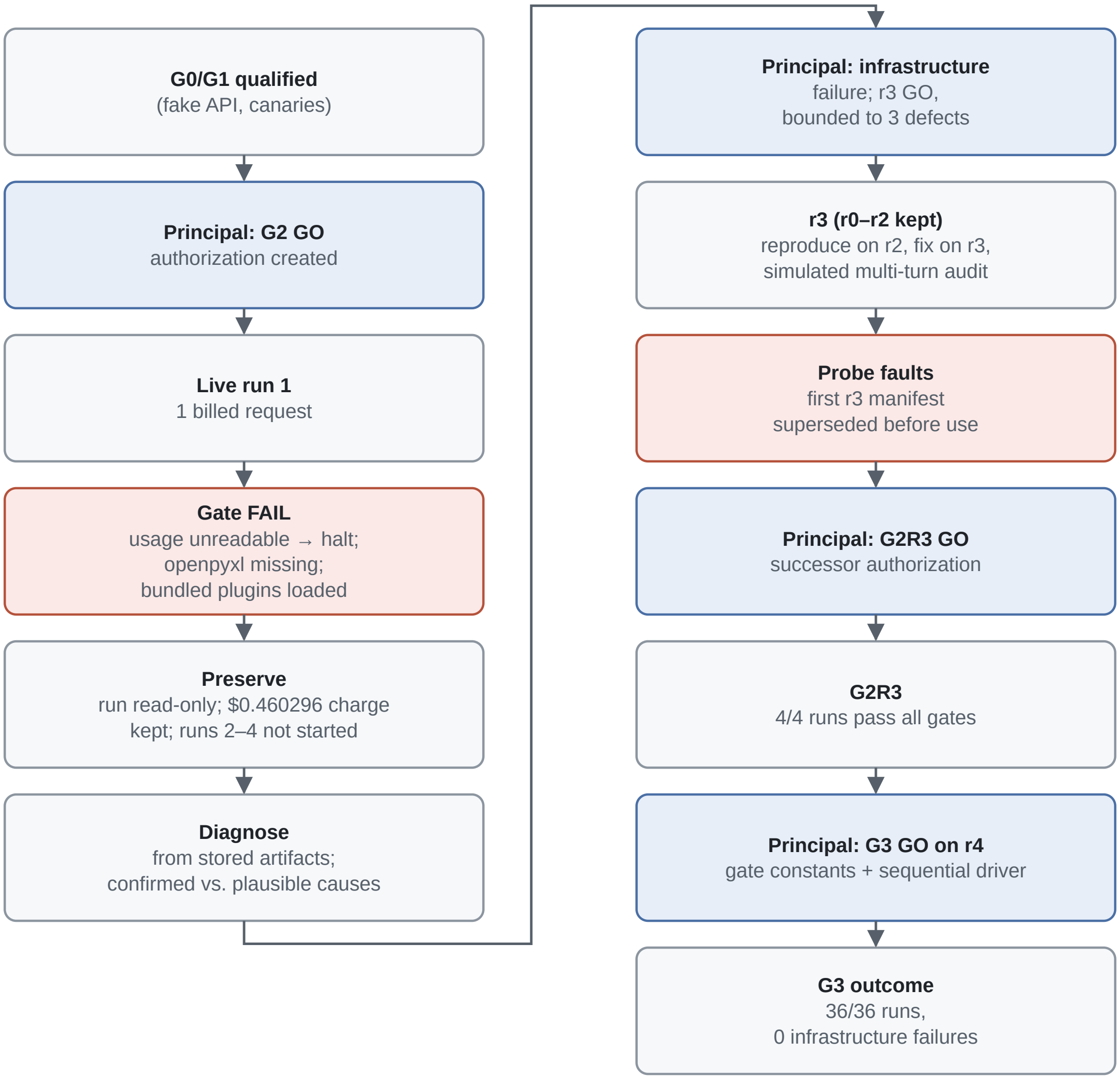

**Figure 4.** The failure-correction cycle in SKV-01: failure, preservation, bounded correction and requalification.

## 10. Limitations

1. **Authorship.** The same AI agent wrote the specification, generator, oracle and scorer. They are separately implemented, with tested code-level separation, but have a common author and possibly common assumptions. Before release, an AI-assisted review recalculated the oracle's accounting relationships from the workbook inputs without running its code, confirmed all six planted defects and found no material deficiency for the tested corpus. It did not rerun the LibreOffice perturbation tests or negative controls; it is not an independent human verification (E37).

2. **Review independence.** The review was contextually separate (ChatGPT) but conducted by the Principal, who also ruled. Neither statistical independence nor error correlation of the AI systems has been established. Raw review transcripts are not in the SKV-01 records. Findings are recorded through the Principal's texts, which do not separate ChatGPT-drafted recommendations from adopted rulings.
3. **No independent human re-execution** of the results is recorded. Reproductions recorded in rulings were performed in the AI-assisted review context.
4. **Ceiling effect, on detection and localization only.** In these small workbooks (about 300 cells), every non-empty cell of every sheet was printed into the experimental agent's context in one step. That shows the information was available, not that every cell was evaluated. The results say nothing about large workbooks, sampling behaviour or other defect classes. The ceiling risk was identified in the G2R3 smoke report before G3 was authorized (Section 8).
5. **What the comparison measures.** It covers the skill as the client delivers it, on top of a prompt that already contains auditing guidance. It does not isolate the skill text.
6. **Structured claims only.** Explanations are not verified by the scorer.
7. **Small n.** There were 3 repetitions per cell. The protocol specifies descriptive analysis only, and no significance test is reported.
8. **Adjudication pending.** The 27 unmatched findings have not been adjudicated. The blinded package and adjudication criteria have been approved; the adjudication was outstanding at this version. Until it is complete, no claim is made about how many unmatched findings are incorrect, and none is counted as a false positive.
9. **Unconfirmed cause.** The cause of the first live failure (compression) is consistent with the evidence, not confirmed.
10. **Client-side loading.** Bundled client skills and plugins were loaded but inert in every inspected request; this is observed, not guaranteed.
11. **Administrative controls.** Some controls (who creates authorization files, not opening the key file) depend on the agent following instructions rather than on technical enforcement.
12. **Narrow scope.** One model, one effort level, one skill, one financial-model archetype, and a prompt that already contained auditing guidance. This is a demonstration of method, not a benchmark.

## 11. Transferable value

**Table 12.** Generalizable principles and their implementation in SKV-01.

| Generalizable principle | SKV-01 implementation |
| --- | --- |
| An AI claim is not a result until the appropriate evidence supports it | The hierarchy of evidence (Section 1.1) |
| Freeze requirements before implementation; correct only by addendum | Plan v2, protocol v2, addenda A–D |
| Independent ground truth; never trust the producer's claims | Oracle with perturbation tests |
| Qualify instruments: negative controls and mutation testing | Scorer mutants, oracle negative controls |

| Generalizable principle | SKV-01 implementation |
| --- | --- |
| Layered verification (in SKV-01, each successive layer found additional deficiencies) | Section 5 |
| Evidence at the boundary, not inferred from inputs | Verbatim skill text in the captured request |
| Human authorization records naming exact versions | Authorization files with manifest hashes |
| Distinguish technical enforcement from administrative control | Section 4.2 |
| Preserve failures; use new identifiers for retries | Failed run kept; restart under new identifiers |
| Separate infrastructure failure from experimental outcome | Infrastructure gate failures (harness or proxy checks, e.g. unreadable usage data) halt the run; the run is preserved and kept out of the results (G2 run 1). The frozen outcome rules apply unchanged: F1–F3 decide whether a run is assessable, and F4–F6 classify each planted defect in assessable runs |
| Report negative and ceiling results plainly | The G3 report |

**Where the methodology applies:**

- **AI-assisted software development:** treat agent output as an assertion; require mutation-tested suites and frozen acceptance criteria.
- **Enterprise AI deployment:** authorization records for costly or data-touching actions; boundary-level configuration evidence; preserved failure records.
- **AI agent evaluation:** paired, repeated designs with a seeded execution order; instrument qualification; blinded adjudication.
- **Scientific research:** the frozen protocol as pre-registration; deviation records.
- **V&V, quality control, failure analysis:** calibration before measurement; confirmed vs. plausible causes; bounded correction.
- **Safety-critical development:** the same governance pattern, *subject to domain-specific standards that SKV-01 did not attempt.*

**Proportionality of verification effort.** Verification costs time and attention, and its value falls as the remaining risk falls. In SKV-01 the instruments on which every result depended received the most checking: the scorer was mutation-tested, and the oracle was checked with negative controls and perturbation tests and later reviewed in the AI-assisted context. Late in the project, the Principal stopped further rounds of record and document review because they no longer reduced risk to the engineering decision. The rule is to stop adding verification once more work no longer materially improves the decision it supports, and to say what was not checked. This is not a claim that every administrative check in SKV-01 was proportionate; the limitations that remain are those disclosed in Section 10.

In SKV-01 these established practices remained effective, and found real deficiencies, when the implementer was an AI.

## 12. Conclusions

1. **The method produced a defensible answer to a narrow question.** Both configurations used the same auditing prompt. Detection and localization did not differ between them (both at ceiling, a risk identified before G3). Verified structured diagnosis was lower with the skill: 15/18 (83.3%) against 18/18 (100%), from three classification failures. Two of them, both on the W5 cash tie-out defect, together meet the frozen recurrence criterion (missed in two of three repetitions, with the defect correctly localized each time); the third, on W6, does not. Mean API cost was 25.2% higher and mean execution time 14.0% longer with the skill. Under the tested conditions, the skill-enabled configuration therefore showed no benefit on the measured criteria, at higher cost and time. The skill text's causal contribution was not isolated.
2. **The author judged that further skill optimization was not justified.** No compelling optimization target was established under the tested conditions. This is the Principal's engineering judgment, explicitly adopted and separate from the observation in conclusion 1. It was reported as such, without changing the benchmark. Commercial demand was not tested.
3. **The system did not pass verification throughout.** It failed under separate-context AI-assisted review and in live execution, and was corrected and requalified each time. Those failures were the most informative moments of the project.
4. **In SKV-01, successive verification layers found deficiencies the earlier ones had not.** Separate-context AI-assisted review, testing, mutation, simulation and live execution proved complementary here. This is not a claim of universal necessity or sufficiency.
5. **Human authority was continuous.** The author reviewed and adopted the experimental decisions, authorized progression through the major gates, and created the execution-authorization records. AI systems supplied recommendations, implementation and review assistance; approval authority remained with the author (Sections 3.1, 7.5).
6. **The conclusions are bounded.** The limited corpus, ceiling effects, client-side delivery differences and the outstanding blinded adjudication constrain broader conclusions (Section 10). Independent reproduction remains outstanding.
7. **Whether supplementary agent instructions justify their cost is an empirical question.** It should be established by measurement rather than assumed. In SKV-01, a protocol-driven method answered it for one skill under defined conditions.

## 13. AI-assistance disclosure

Several AI systems took part in SKV-01 and in preparing this report. Their roles are stated here; Section 4.1 discusses what independence they do and do not provide.

- **The Principal (the author, human).** Set the objective and scope; chose the architecture; reviewed protocols, implementation, results and drafts; issued every ruling; created the authorization records and the API credential; approved all expenditure. The author is accountable for every conclusion and for this report.
- **Claude Code (Anthropic), the host-side implementation agent.** Investigated the environment; drafted the plans, protocols, addenda and authorization drafts; wrote the generator, oracle, scorers, sandbox, proxy, ledger, harness and driver; qualified the instruments; executed the authorized runs; diagnosed failures; drafted this report and its earlier internal versions from the project records, under the author's direction. For this public version it drew the figures, drafted the related-work section, and checked each reference against its original source (the arXiv record, the publisher's or Crossref record, or the standards body's page). That reference check, including the check of references added in the final revision, was AI-performed. This public version was drafted with Claude Code (Claude Opus 5.5); the author reviewed and revised it and is responsible for its content.

- **Claude Sonnet 5.5 (Anthropic), the model under test.** Run by a separate Claude Code client process inside the sandbox. It produced the experimental outputs only and had no role in design, analysis or writing.
- **ChatGPT (OpenAI), the AI-assisted review context.** The author used ChatGPT, in a context separate from the implementation session, to review the protocols, the hashed review package, the results and the drafts. That review produced findings and recommendations, including reproduction of scorer fixtures, recalculation of costs and research into published list prices. Before release it also performed the AI-assisted oracle review (Section 10; Appendix A, E37). Some texts the author transmitted to the implementation session may have been drafted in that context; the records do not separate those passages from the author's own words. The ChatGPT model version is not recorded.

No step described in this report was independently re-executed by a human unless the text says so.

## 14. Artifact availability

The SKV-01 project archive (protocols, source revisions, manifests, run records, ledger and review packages) is not published with this report. Qualified reviewers may request access to the redacted archive for verification by contacting the author. Appendix A identifies each artifact by its archive-relative path and the first eight digits of its SHA-256 hash, and Table 14 gives full hashes for selected artifacts, so that a released copy of a listed artifact can be checked against its identifier. These identifiers do not by themselves establish the integrity of the whole archive. Private host paths and credentials have been removed from this public version. The pinned skill is Anthropic's published `audit-xls` skill (Appendix A, E2).

## Competing interests and funding

SnailSafe AI is an independent, self-funded commercial research lab. The author is its founder and has a commercial interest in its research and evaluation services. SKV-01 was commercially motivated: it investigated whether optimizing `audit-xls` could become a commercially useful service, and the result reported here was unfavourable to that opportunity (Sections 1, 7.6). The author and SnailSafe AI have no affiliation with, and receive no funding from, Anthropic or OpenAI; the author is a paying customer of both and paid for all API calls and AI services used in the project. No external funding was received.

# Appendix A. Evidence appendix

**Evidence status categories:**

- **[PR]** Principal record: a decision issued by the Principal as an instruction, or a record the Principal personally created (authorization files, credential, prices). A ruling is a decision about the evidence, not evidence itself.
- **[AIR]** AI-assisted review finding: a review observation or recommendation from the Principal's ChatGPT review context, transmitted in the Principal's texts. It is not a ruling unless adopted, and not independent human verification. Whether a step involved human re-execution is not recorded unless stated.
- **[AR]** Implementation-agent reported: produced or measured by the agent, with an artifact, and not independently reproduced.
- **[RE]** Re-derived on 2026-12-05 by the implementation agent from raw records. This is not independent.
- **[EO]** Empirical observation from preserved execution records.
- **[H]** Hypothesis.
- **[EJ]** Engineering judgment.
- **[OL]** Outstanding limitation.

Paths are relative to the root of the SKV-01 project archive (Section 14). Hashes in parentheses are the first eight hexadecimal digits of a file's SHA-256; they identify artifacts. Table 14 gives full hashes for selected artifacts. Neither establishes the integrity of the whole archive. Dates are local (UTC−8).

**Table 13.** Evidence appendix: claims, evidence status and source artifacts.

| # | Claim | Status | Source artifact (hash) |
| --- | --- | --- | --- |
| E1 | Objective: "establish whether … audit-xls … exhibits reproducible failures" | PR | `_records/PRINCIPAL_DIRECTIVES_20261204.md` (`49936056`) |

| # | Claim | Status | Source artifact (hash) |
| --- | --- | --- | --- |
| E2 | Skill identity pinned (commit `bb4a2b3e`, SKILL.md `df771f6b`) | AR | `_records/AUDIT_XLS_PIN_IDENTITY.json` (`d062a754`) |
| E3 | Feasibility claims labelled; six discoveries | AR | `SKV01_UBUNTU_STAGE1A_FEASIBILITY_v1.md` (`96cbdf99`) |
| E4 | Corrections R1–R4; Stage 1a GO, Stage 1b HOLD | PR | Directive 2 (as E1) |
| E5 | Plan v2 frozen before implementation | AR | `SKV01_STAGE1A_PLAN_v2.md` (`8b5356ae`); `manifests/PLAN_v2_FROZEN.sha256` |
| E6 | Stage 1a 8/8 criteria; oracle O1–O8; 9 failures corrected | AR | `reports/SKV01_STAGE1A_COMPLETION.md` (`64f1cf56`) |
| E7 | Oracle negative controls 3/3 | AR | `reports/oracle/oracle_negative_controls.json` (`2b6da7d8`) |
| E8 | Stage 1a scorer 46/46 fixtures; mutation 28/28 | AR; fixture reproduction AIR | `reports/scorer/mutation_report.json` (`51744698`); R-2 |
| E9 | 84 manifest entries verified; defect origins confirmed; 3 scorer defects found | AIR | `review_package/SKV01_REVIEW_PACKAGE_20261204.tar.gz` (`86523899`); `_records/PRINCIPAL_RULINGS_STAGE1A_TO_G3.md` R-2 (`b4d9f713`) |
| E10 | Protocol v2 frozen before Stage 1b code; hash matched | AR; hash match AIR/PR | `stage1b/SKV01_STAGE1B_PROTOCOL_v2_20261204.md` (`136ad2cd`); R-3 |
| E11 | Stage 1b scorer fixtures incl. review cases; mutation 33 killed + 2 equivalent of 35, counted after the missing fixture was added | AR | `stage1b/reports/SKV01_G0_G1_REPORT_20261204.md` (`44d521f9`); `stage1b/reports/mutation1b_report.json` (`8da82e27`) |
| E12 | `--bare` omits skill content; 65/65 vs 0/65 rule | AR (from captured requests) | G0/G1 report §5; `stage1b/qualification/q6_final.json` (`17faefa9`); Addendum A (`b34568d8`) |
| E13 | Extra TLS handshake disclosed; test-design fault | AR; diagnostic authorized PR | `stage1b/reports/SKV01_G1_TLS_BUDGET_REPORT_20261204.md` (`264b8391`); R-3 |
| E14 | Published list prices entered the record through ruling R-3; the prices were researched in the AI-assisted review context | PR (entry); AIR (research) | `stage1b/pricing.json`; R-3 |
| E15 | Authorization records created by the Principal | PR | `stage1b/AUTHORIZATION_G2.json` (`70fe582f`), `_G2R3.json` (`419a90db`), `_G3.json` (`a884b5fe`) |
| E16 | First live run failed; three defects; run preserved | EO + AR | `stage1b/reports/SKV01_G2_STOP_REPORT_20261204.md` (`bd52d198`); `stage1b/run/g2_W5_A/` |
| E17 | Compression as cause: consistent, not confirmed | H | Addendum C (`12af2131`); G2R3 readiness report (`46c3c17c`) |
| E18 | r3 bounded corrections; first r3 manifest superseded | AR | Addendum C; `stage1b/STAGE1B_SOURCE_MANIFEST_r3.sha256` (`563e86e3`) |
| E19 | G2R3 4/4 gates pass; ceiling risk identified before G3; costs recalculated in review | EO + AIR | `stage1b/reports/SKV01_G2R3_SMOKE_REPORT_20261204.md` (`6af0baa8`); R-8 |

| # | Claim | Status | Source artifact (hash) |
| --- | --- | --- | --- |
| E20 | r4 = the minimum gate constants in `harness1b.py`, plus the new sequential driver `g3_driver.py`; all else byte-identical to r3. Driver accepted in R-9 | AR; acceptance PR | Addendum D (`10c77e66`); `stage1b/STAGE1B_SOURCE_MANIFEST_r4.sha256` (`d5a47ccf`) |
| E21 | Late seed recorded as a deviation | AR; acceptance PR | `stage1b/DEVIATION_G3_SEED_20261205.md` (`6401625a`); R-9 |
| E22 | G3 36/36; 0 gate failures; T-B, T-A, T-C counts; F5 ×3; coverage 1.0 | EO; counts RE | `stage1b/g3/runs/*.json`; `stage1b/g3/g3_aggregate.json` (`4dbe1452`); `stage1b/reports/SKV01_G3_REPORT_20261205.md` (`307bf402`) |
| E23 | B's misclassified explanations substantively correct (the implementation agent's reading; not independently confirmed) | EJ | `stage1b/g3/runs/g3_r1_W5_B.json`, `g3_r3_W5_B.json`, `g3_r3_W6_B.json` |
| E24 | Skill instruction may bias towards the balance-sheet label | H | `skills_pinned/audit-xls/SKILL.md` lines 63, 153 |
| E25 | G3 spend $1.069920; ledger $1.688451 (G2 run 1 settled conservatively at $0.460296; client accounting $0.015384); means $0.0264 / $0.0330; times 11.26 / 12.83 s | EO; RE | `stage1b/ledger/ledger.jsonl` (`d71fba03`); run records |
| E26 | 27 unmatched findings in a blinded packet; key held separately | AR | `stage1b/g3/adjudication_packet/packet.json` (`a98297a9`) |
| E27 | All manifests verify after G3 | AR | `manifests/SOURCE_MANIFEST.sha256`; `stage1b/STAGE1B_SOURCE_MANIFEST*.sha256` |
| E28 | Generator, oracle and scorer by the same agent | OL | Stage 1a completion §7 |
| E29 | Raw review transcripts not in SKV-01 records | OL | Only the rulings record findings |
| E30 | Total project cost beyond API spend not measured | OL | Not recorded |
| E31 | Review conducted by the Principal via ChatGPT, separate from the implementation session; v1 review and revision items | PR | `_records/PRINCIPAL_REVIEW_CASE_STUDY_V1_20261205.md` (`ca5f455d`) |
| E32 | Principal reviews of report drafts v2 and v3 | PR | `_records/PRINCIPAL_REVIEW_METHODOLOGY_DRAFTS_20261206.md` (`21355ec9`); `_records/PRINCIPAL_REVIEW_FINAL_DOCUMENTATION_20261207.md` (`c63445cb`) |
| E33 | Blinded adjudication package r3: the 27 unmatched findings, workbooks, reference specification, approved criteria (four frozen primary classifications; unsupported findings under `unclear`), form, and the rule that the returned form is frozen before unblinding; linking keys held separately | AR; approval PR | `review_packages/SKV01_G3_ADJUDICATION_BLINDED_r3_20261208.tar.gz` (`2982caaf`) |
| E34 | Oracle review package r3: specification, oracle source, tests and recorded results, with the checklist (including the frozen O4 perturbation conditions); host paths redacted; the generator released only on the reviewer's stated reason and the Principal's authorization | AR; approval PR | `review_packages/SKV01_ORACLE_REVIEW_r3_20261208.tar.gz` (`48ee900a`) |

| # | Claim | Status | Source artifact (hash) |
| --- | --- | --- | --- |
| E35 | The Principal's bounded correction of the adjudication criteria and clarification of the oracle checklist, and the approval of both r3 packages | PR | `_records/PRINCIPAL_REVIEW_AUTHORIZATION_PREPARATION_20261208.md` (`2f05c850`); approval in the session record |
| E36 | Blinded adjudication outstanding at this version | OL | Review status note; Section 10 |
| E37 | AI-assisted oracle review: disposition ACCEPT; reviewed technical artifacts confirmed byte-identical to package r3 | AIR (review); PR (disposition) | `_records/ORACLE_REVIEW_DISPOSITION_20261209.md` (`caafae57`) |
| E38 | The Principal's publication disposition: decision not to pursue skill optimization adopted as an engineering judgment; descriptive G3 results accepted for the tested corpus | PR | `_records/PRINCIPAL_PUBLICATION_DISPOSITION_20261212.md` (`ea4d0872`) |

Full SHA-256 hashes of selected artifacts: the root manifests and the files the G3 authorization binds. They identify these files; they do not by themselves establish the integrity of the rest of the archive.

**Table 14.** Root manifests and authorization-bound files: full SHA-256 hashes.

| Artifact | Role | SHA-256 |
| --- | --- | --- |
| `manifests/PLAN_v2_FROZEN.sha256` | Frozen Stage 1a plan v2 | `717017b059f6d90f82788fa8d1bf440535c51e23350892aeefa0bf3aa2c3893d` |
| `manifests/SOURCE_MANIFEST.sha256` | Stage 1a source manifest | `cdb1cea7cb1d8554be0b35f3a38c34c3a5d4aca0a04acc6ecf026bf0369f613f` |
| `stage1b/PROTOCOL_v2_FROZEN.sha256` | Frozen Stage 1b protocol v2 | `051b81cd5e05695f09523bc4ed480aea048279196cdb5a8038b78a03c502b631` |
| `stage1b/SKV01_STAGE1B_PROTOCOL_v2_20261204.md` | Protocol v2, as named in the G3 authorization | `136ad2cdc544f881a833c1ea611e7a33508def97db7f3cebffc05ccbd5ce656c` |
| `stage1b/STAGE1B_SOURCE_MANIFEST_r3.sha256` | Source revision r3 (G2R3) | `563e86e3a8ac8909d7b678a2552ccef4dac12645082b10de85f4b5e02bd0b27b` |
| `stage1b/STAGE1B_SOURCE_MANIFEST_r4.sha256` | Source revision r4, as named in the G3 authorization | `d5a47ccf708bca6d7b8441b30457d10afe6e771bc5bda43e9ef52bb2ebe74a1f` |
| `stage1b/AUTHORIZATION_G3.json` | G3 authorization record | `a884b5fe7975aebdd1ae56190e5d130a483dfe16e11ac92f163db4855a25c838` |
| `stage1b/ledger/ledger.jsonl` | Expenditure ledger after G3 | `d71fba037417b763d8cc5dc5a33fd3ce1b70bdeffbba0681841b94697e331308` |
| `stage1b/g3/g3_aggregate.json` | G3 aggregate results | `4dbe14524c8cb3420e38d2040eef921cb4a87cdd476263afe50c1923831369a2` |

**Records of the Principal's texts.** The `_records/` files reproduce verbatim the texts the Principal transmitted to the implementation session. They do not establish whether a passage was written by the Principal or drafted in the ChatGPT review context. None contains credentials.

# Appendix B. Glossary

Historical project labels are kept as they appear in the records; this glossary explains them.

**Table 15.** Glossary of project labels and terms.

| Term | Meaning |
| --- | --- |
| Principal | The human engineering authority; the author of this report |
| Implementation agent | The host-side Claude Code session that built and operated the test system |
| Experimental agent | The sandboxed Claude Code client running the model under test (Claude Sonnet 5.5) |
| Configuration A / B | A: no skill. B: the pinned `audit-xls` skill, as delivered by the client |
| W1–W6 | The six synthetic workbooks: W1 and W2 clean controls; W3–W6 with planted defects |
| D1, D4, D10 | Planted defect classes: formula pasted over with its value; SUM range that omits a row; cash cell linked to the wrong year |
| Clean twin | The defect-free version of a defective workbook, used by the oracle |
| Generator, oracle, scorer | The program that built the corpus; the separately implemented program that derives ground truth from workbook inputs; the deterministic programs that score model outputs |
| Negative control | A deliberately mutated copy of a clean workbook, used to check that the oracle detects a known change |
| Mutation testing | Planting small faults in the scorer to check that its fixtures detect them |
| T-A, T-B, T-C | Tiers per planted defect: numeric inconsistency detected; causal cell identified; verified structured diagnosis (cell, category and verified structured evidence) |
| Infrastructure gate failure | A harness or proxy check that halts a run (e.g. unreadable usage data); the run is preserved and kept out of the results |
| F1–F3 | Run-level outcomes under the frozen rules: invocation, audit completion, output format; they decide whether a run is assessable |
| F4, F5, F6a, F6b | Defect-level failures in assessable runs: localization, classification (right cell, wrong category), missing causal evidence, fabricated claim |
| Recurrent failure | Under the frozen protocol, T-C missed in at least 2 of exactly 3 assessable repetitions of one planted defect in one configuration |
| Unmatched finding | A finding that matches no planted defect; not counted as a false positive until blinded adjudication |
| Stage 1a, Stage 1b | Construction and qualification of the corpus, oracle and scorer; then the live-execution harness and experiment |
| G0, G1, G2, G2R3, G3 | Gates: preparation; qualification without a credential; first live smoke test; smoke test repeated on revision r3; the full experiment |
| r0–r4 | Successive source revisions of the Stage 1b system; earlier revisions were kept, not overwritten |
| R1–R4 | The Principal's corrections to plan v1 |
| R-1 to R-9 | The Principal's rulings, filed in the rulings record (E9) |
| Addenda A–D | Frozen amendments to protocol v2, each made by a recorded decision |
| GO / HOLD | A ruling that authorizes the next step, or withholds authorization |
| Proxy, ledger | The host-side component that injects the credential and meters spending; its append-only record of reservations and settlements |
| Evidence codes | PR, AIR, AR, RE, EO, H, EJ, OL; defined at the start of Appendix A |